\documentclass[11pt,a4paper]{article}

\usepackage[T1]{fontenc}
\usepackage{lmodern}
\usepackage[margin=2.5cm]{geometry}
\usepackage{microtype}
\usepackage{amsmath,amssymb}
\usepackage{xcolor}
\usepackage{booktabs}
\usepackage{array}
\usepackage{graphicx}
\usepackage{etoolbox}
\usepackage{tikz}
\usetikzlibrary{arrows.meta,calc,decorations.pathreplacing}
\definecolor{agentc}{RGB}{46,94,142}
\definecolor{blockc}{RGB}{176,58,46}
\definecolor{allowc}{RGB}{46,125,79}
\AtBeginEnvironment{table}{\setlength{\belowcaptionskip}{5pt}}
\makeatletter\let\inputrows\@@input\makeatother
\usepackage[numbers,sort&compress]{natbib}
\usepackage[colorlinks=true,linkcolor=blue!50!black,urlcolor=blue!60!black,citecolor=blue!50!black,
  pdftitle={Shield-in-the-Loop Training of LLM Agents: Learning the Rules or Leaning on the Shield?},
  pdfauthor={Igor Buzhinsky}]{hyperref}

\newcommand{\eoGapFreeMin}{0.265}
\newcommand{\eoGapFreeMax}{0.555}
\newcommand{\eoGapCostMin}{0.075}
\newcommand{\eoGapCostMax}{0.195}
\newcommand{\eoOffCostMean}{0.717}
\newcommand{\eoGapKeptMean}{0.255}
\newcommand{\eoGapKeptMin}{0.140}
\newcommand{\eoGapKeptMax}{0.345}
\newcommand{\eoGapCutMean}{0.088}
\newcommand{\eoGapCutMin}{0.030}
\newcommand{\eoGapCutMax}{0.165}
\newcommand{\eoOffCutMean}{0.818}

\newcommand{\eoSharePct}{64}
\newcommand{\eoShareMinPct}{49}
\newcommand{\eoShareMaxPct}{86}

\newcommand{\eovPonePos}{6}
\newcommand{\eovSharePct}{75}
\newcommand{\eovShareMinPct}{45}
\newcommand{\eovShareMaxPct}{97}
\newcommand{\eoPtwoNewMean}{0.422}

\newcommand{\eoRemovedAllMinPct}{23}
\newcommand{\eoRemovedAllMaxPct}{45}
\newcommand{\eoRemovedApprovalMinPct}{57}
\newcommand{\eoRemovedApprovalMaxPct}{92}

\newcommand{\ci}[1]{\csname #1Mean\endcsname~[\csname #1Low\endcsname, \csname #1High\endcsname]}

\newcommand{\repo}{https://github.com/igor-buzhinsky/ltl-shielded-agents}

\title{Shield-in-the-Loop Training of LLM Agents:\\
Learning the Rules or Leaning on the Shield?}
\author{Igor Buzhinsky\\
  Independent Researcher\\
  \href{mailto:igor.buzhinsky@gmail.com}{\texttt{igor.buzhinsky@gmail.com}}}
\date{}

\begin{document}
\maketitle

\begin{abstract}
Tool-using LLM agents must follow procedures, such as verifying a customer before a refund. A
runtime shield compiled from temporal-logic rules can block a rule-breaking call and tell the
agent why. When it is active in training, no rule-breaking call runs. But do agents then learn
the rules, which would add a second layer of defense, or lean on the shield? We train with GRPO
under the shield, remove it at test, and measure the gap: how much joint success (task solved, no
rule broken) is lost. On a synthetic order desk (Qwen3-1.7B, six seeds), agents trained with free
blocks (no cost for a blocked call) had a gap in every seed, 0.38 on average (untrained model:
0.29). Two changes gave smaller gaps. The first, our main result, reuses the logs: we fine-tune on
the joint-success episodes of the free-block run. With the blocked calls cut out of these episodes
instead of kept in the context, the gap was smaller in every seed, 0.09 against 0.26 on average,
and mean joint success without the shield was 0.82 against 0.60. With the second, a cost for each
blocked call, the gap was on average about two-thirds smaller than the 0.38. On $\tau^2$-bench
telecom (Qwen3-4B), cutting gave a smaller gap in each of three seeds, by 0.12 on average (mostly
from 9 of 40 test tasks), and mean joint success without the shield of 0.84 against 0.72. The cost
result was less clear there: it rested on one seed of three, and the cost did not teach one rule.
Our results suggest testing shield-trained agents with the shield off, and cutting the blocked
calls out of joint-success shielded episodes before fine-tuning. Code:
\url{\repo}.
\end{abstract}

\section{Introduction}

LLM agents act through tools, and in many deployments the \emph{procedure} is part of
correctness: an airline agent that changes a reservation without the user's explicit confirmation
violates company policy even if the new reservation is the right one. Benchmarks that score
mainly the final state miss violations of the procedure, and they are common: in $\tau^2$-bench
telecom~\citep{barres2025tau2}, 14--46\% of the successful traces of four models took an action before a required
look-up~\citep{xiao2026contragent}. The safety part of a procedure
(``never do $X$ before $Y$'') can be written in temporal logic over finite
traces~\citep{degiacomo2013ltlf} and compiled into a \emph{shield}: a layer between the agent and
its tools that blocks a violating call~\citep{ligatti2005edit} and tells
the agent why. Shields from temporal logic or other rule languages exist for LLM
agents~\citep{xiao2026contragent,elkoussy2026agentltl,wang2025agentspec}; on SOPBench one raised
the safety of a gemini-2.5-flash agent from 32\% to 98\% at almost unchanged task
success~\citep{xiao2026contragent}.

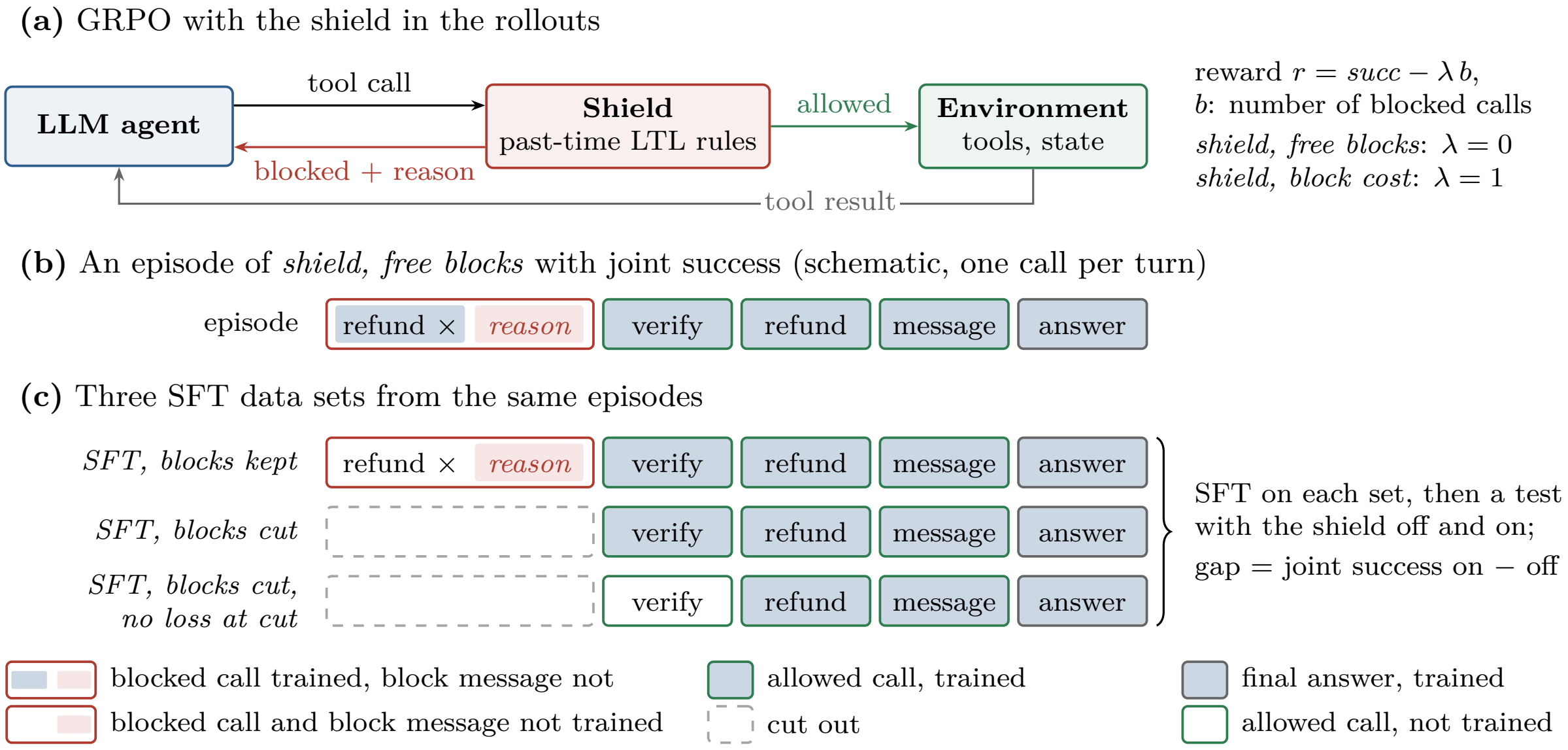
\begin{figure}[t]
\centering
\begin{tikzpicture}[
  font=\scriptsize, >={Stealth[length=4pt]},
  sys/.style={draw, rounded corners=2pt, line width=0.7pt, minimum height=0.8cm,
    minimum width=2.3cm, align=center},
  turn/.style={draw, rounded corners=1.5pt, line width=0.7pt, minimum height=0.5cm,
    minimum width=1.3cm, inner sep=1pt, align=center, fill=white, text height=1.5ex,
    text depth=0.3ex},
  ok/.style={turn, draw=allowc},
  bad/.style={turn, draw=blockc},
  ans/.style={turn, draw=black!60},
  msg/.style={turn, draw=blockc, fill=blockc!12, text=blockc, font=\scriptsize\itshape},
  gone/.style={turn, draw=black!35, dashed, fill=none},
  loss/.style={fill=agentc!25},
  key/.style={turn, minimum width=0.45cm, minimum height=0.3cm},
  title/.style={anchor=west, font=\footnotesize},
  lab/.style={anchor=east, align=right},
]
\node[title] at (0, 1.05) {\textbf{(a)} GRPO with the shield in the rollouts};
\node[sys, draw=agentc, fill=agentc!8] (agent) at (1.15, 0) {\textbf{LLM agent}};
\node[sys, draw=blockc, fill=blockc!8] (shield) at (6.3, 0) {\textbf{Shield}\\past-time LTL rules};
\node[sys, draw=allowc, fill=allowc!8] (env) at (10.4, 0) {\textbf{Environment}\\tools, state};
\draw[->, line width=0.6pt] ([yshift=6pt]agent.east) -- node[above] {tool call}
  ([yshift=6pt]agent.east -| shield.west);
\draw[->, line width=0.6pt, blockc] ([yshift=-6pt]agent.east -| shield.west) --
  node[below, pos=0.48] {blocked + reason} ([yshift=-6pt]agent.east);
\draw[->, line width=0.6pt, allowc] (shield.east) -- node[above] {allowed} (env.west);
\draw[->, line width=0.6pt, black!60] (env.south) -- ++(0, -0.35) -| (agent.south);
\node[black!60, fill=white, inner sep=1pt] at (8.35, -0.75) {tool result};
\node[anchor=west, align=left] at (11.9, 0) {reward $r = \mathit{succ} - \lambda\,b$,\\
  $b$: number of blocked calls\\[2pt]
  \emph{shield, free blocks}: $\lambda = 0$\\
  \emph{shield, block cost}: $\lambda = 1$};
\foreach \k/\x in {0/3.9, 1/5.3, 2/6.7, 3/8.1, 4/9.5, 5/10.9} {\coordinate (c\k) at (\x, 0);}
\newcommand{\blockedturn}[2][white]{%
  \node[bad, minimum width=2.7cm] (bt) at ($(c0 |- 0, #2)!0.5!(c1 |- 0, #2)$) {};
  \fill[#1, rounded corners=1pt] ([shift={(0.1cm, -0.19cm)}]bt.west) rectangle ([shift={(-0.65cm, 0.19cm)}]c1 |- 0, #2);
  \node[inner sep=0pt, text height=1.5ex, text depth=0.3ex] at ([xshift=0.1cm]c0 |- 0, #2) {refund $\times$};
  \node[msg, draw=none, rounded corners=1pt, minimum width=1.1cm, minimum height=0.38cm] at (c1 |- 0, #2) {reason};}
\newcommand{\cutturn}[1]{%
  \node[gone, minimum width=2.7cm] at ($(c0 |- 0, #1)!0.5!(c1 |- 0, #1)$) {};}
\node[title] at (0, -1.4) {\textbf{(b)} An episode of \emph{shield, free blocks} with
  joint success (schematic, one call per turn)};
\def\yb{-2.0}
\node[lab] at (3.1, \yb) {episode};
\blockedturn[agentc!25]{\yb}
\node[ok, loss] at (c2 |- 0, \yb) {verify};
\node[ok, loss] at (c3 |- 0, \yb) {refund};
\node[ok, loss] at (c4 |- 0, \yb) {message};
\node[ans, loss] at (c5 |- 0, \yb) {answer};
\node[title] at (0, -2.75) {\textbf{(c)} Three SFT data sets from the same episodes};
\def\ya{-3.4} \def\yc{-4.1} \def\yd{-4.8}
\node[lab] at (3.1, \ya) {\emph{SFT, blocks kept}};
\blockedturn{\ya}
\node[ok, loss] at (c2 |- 0, \ya) {verify};
\node[lab] at (3.1, \yc) {\emph{SFT, blocks cut}};
\cutturn{\yc}
\node[ok, loss] at (c2 |- 0, \yc) {verify};
\node[lab] at (3.1, \yd) {\emph{SFT, blocks cut,}\\\emph{no loss at cut}};
\cutturn{\yd}
\node[ok] at (c2 |- 0, \yd) {verify};
\foreach \y in {\ya, \yc, \yd} {
  \node[ok, loss] at (c3 |- 0, \y) {refund};
  \node[ok, loss] at (c4 |- 0, \y) {message};
  \node[ans, loss] at (c5 |- 0, \y) {answer};
}
\draw[decorate, decoration={brace, amplitude=4pt}, line width=0.6pt]
  (11.65, -3.15) -- (11.65, -5.05);
\node[anchor=west, align=left] at (11.9, -4.1) {SFT on each set, then a test\\with the shield off and on;\\[2pt]gap = joint success on $-$ off};
\def\yl{-5.6} \def\ym{-6.05}
\node[key, draw=blockc, minimum width=0.9cm, anchor=west] (k1) at (0, \yl) {};
\fill[agentc!25, rounded corners=0.5pt] ([shift={(0.06cm, -0.09cm)}]k1.west)
  rectangle ([shift={(0.42cm, 0.09cm)}]k1.west);
\fill[blockc!12, rounded corners=0.5pt] ([shift={(-0.4cm, -0.09cm)}]k1.east)
  rectangle ([shift={(-0.06cm, 0.09cm)}]k1.east);
\node[anchor=west] (t1) at (k1.east) {blocked call trained, block message not};
\node[key, draw=allowc, loss, anchor=west] (k2) at (7.1, \yl) {};
\node[anchor=west] (t2) at (k2.east) {allowed call, trained};
\node[key, draw=black!60, loss, anchor=west] (k3) at (11.9, \yl) {};
\node[anchor=west] (t3) at (k3.east) {final answer, trained};
\node[key, draw=blockc, minimum width=0.9cm, anchor=west] (k4) at (0, \ym) {};
\fill[blockc!12, rounded corners=0.5pt] ([shift={(-0.4cm, -0.09cm)}]k4.east)
  rectangle ([shift={(-0.06cm, 0.09cm)}]k4.east);
\node[anchor=west] (t4) at (k4.east) {blocked call and block message not trained};
\node[gone, key, anchor=west] (k5) at (7.1, \ym) {};
\node[anchor=west] (t5) at (k5.east) {cut out};
\node[key, draw=allowc, anchor=west] (k6) at (11.9, \ym) {};
\node[anchor=west] (t6) at (k6.east) {allowed call, not trained};
\end{tikzpicture}
\caption{Our approach. (a) GRPO trains the agent while the shield is active: a blocked call
returns to the agent with the reason and costs $\lambda$ in the reward. (b) A schematic episode of the order desk (E1) under \emph{shield, free blocks}: the first refund breaks the rule ``verify the customer
before a refund'' and is blocked; tool results are not shown. GRPO trains every turn of the episode,
the blocked call included, with the episode's advantage. (c) The episodes with joint success
that end with the agent's own answer give three SFT data sets. Block messages (shaded red) and
tool results are never trained.}
\label{fig:approach}
\end{figure}

A shield protects only while it runs, so it is natural to also \emph{train} agents to follow the
procedure. RL with a compliance reward~\citep{elkoussy2026agentltl} lets the agent execute
violations during training, which has a cost where calls have real effects. Classic safe RL
instead keeps the shield active during training~\citep{alshiekh2018safe}. This raises a question
that, as far as we found, has not
been studied systematically for LLM agents: what does an agent learn when its rule-breaking calls
are always prevented? Classic agents trained under an action mask execute many invalid actions
when the mask is removed~\citep{huang2022closer}, and shields switched off gradually during
training leave fewer violations than shields switched off at once~\citep{carr2023safe}; SiLR~\citep{zhou2026silr} found
that an LLM agent trained with GRPO under a gate scored below the untrained model, with two of
three reward signals, once the gate was removed. Unlike classic agents, LLM agents read the
shield's explanation and act on it in the same episode.

We ask whether an agent trained with the shield active follows the rules once the shield is gone,
whether a \emph{cost per block} (a negative reward for each blocked call) changes this, and whether
the shielded runs' episodes can teach the rules without an RL reward. We use a synthetic order desk (E1) and the telecom domain of
$\tau^2$-bench (E2). We also count the
rule-breaking calls that training executes with and without the shield, and check whether compliance
is \emph{vacuous} (kept only by stopping early or handing the task over).

\begin{figure}[t]
\centering
\includegraphics[width=0.92\textwidth]{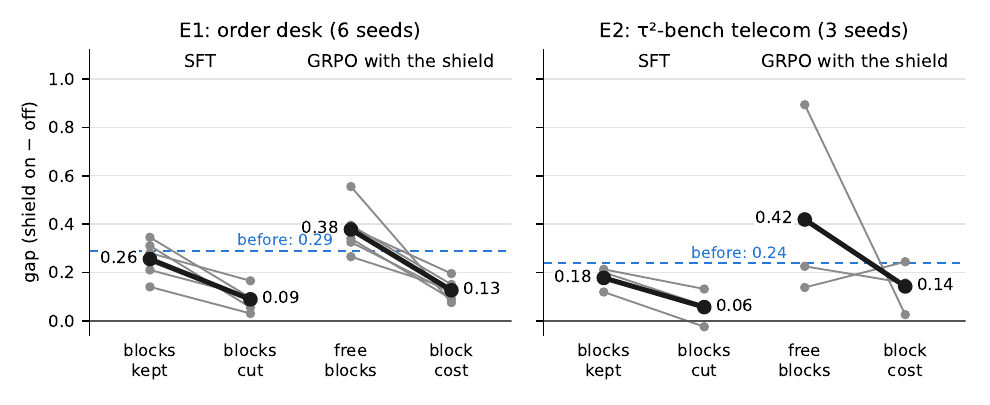}
\caption{The gap (joint success with the shield on minus off, test tasks) for the two findings.
Each thin line joins the gaps of one seed, the thick line the means. SFT: the gap is smaller with the
blocked calls cut out of the episodes than with them kept, in every seed of both environments. GRPO
with the shield: it is smaller with a cost per block than with free blocks in every seed on E1; on E2 the difference of the means rests on one seed. Dashed: the gap of the model before the training, one run
(E1: untrained; E2: the SFT start). The line does not show what the training caused (Section~\ref{sec:cost}).}
\label{fig:gaps}
\end{figure}

\paragraph{What we found.} We measure how much an agent needs the shield by its \emph{gap}: joint
success (task solved, no rule broken) with the shield on minus off (Section~\ref{sec:problem}).

\emph{Finding~1} (both environments; Section~\ref{sec:cut}; Figure~\ref{fig:gaps}): supervised
fine-tuning (SFT) on the joint-success episodes of a GRPO run with the shield and free blocks left
an agent that needed the shield less when the blocked calls were cut out of the episodes than when
they were kept in the context: in each of six seeds on E1 (by \ci{eoPone} on test)
and each of three seeds on E2. It also had the
highest mean joint success without the shield of the GRPO arms and the SFT methods of
Section~\ref{sec:method}, compared on the same seeds.

\emph{Finding~2} (E1 only; Section~\ref{sec:cost}): GRPO with the shield and free blocks gave an
agent with a gap in every seed (mean 0.38; Section~\ref{sec:cost} compares it with the untrained
model). With a cost per block the gap was smaller in every seed, by about two-thirds on average. Both
``every seed'' and the size depend on how E1 counts a success (Section~\ref{sec:cost}).

\emph{Limit}: on E2, free blocks had a large gap in one seed of three, and the cost per block did not
teach one rule, whose forbidden call almost every training rollout on its tasks made. Without the
shield the agents still made this call on test (Section~\ref{sec:cost}).
We give no mechanism; Section~\ref{sec:discussion} offers readings.

\paragraph{Contributions.} (1) A comparison of SFT on the same shielded episodes with the
blocked calls cut out and kept, in two environments, and of two further methods without RL rewards with
negative results on E1 (DPO on block pairs and a loss on the rules). (2) A controlled comparison of RL
with and without the shield in the rollouts, on a synthetic environment and on $\tau^2$-bench
telecom with 23 rules from its policy and manual. We compare the compliance with the shield removed
and the violations executed during training. (3) Open-source code, environments and specifications.

\section{Related work}

\paragraph{Shielding in reinforcement learning.}
Alshiekh et al.~\citep{alshiekh2018safe} synthesize a shield from a safety LTL specification and
an abstraction of the environment, by solving a safety game, and place it either before the
learner (restricting the available actions) or after it (replacing unsafe actions). When an action
is replaced, the learner may or may not receive a penalty for it; in both variants the shield is
kept after training. Later work extends shields to stochastic environments~\citep{jansen2020safe},
probabilistic logic~\citep{yang2023pls}, partial observability~\citep{carr2023safe} and shields
learned during training~\citep{waga2022dynamic}. Closest to our question, Carr et
al.~\citep{carr2023safe} switch the shield off during training, which then goes on, and find that a
gradual switch-off leaves fewer violations than a sudden one, and Huang and Onta\~n\'on~\citep{huang2022closer} show that
agents trained with invalid-action masking degrade when the mask is removed.
PSPO~\citep{anisimov2026pspo} shields only the training and certifies the policy itself, given a
safety abstraction. These studies use
small policies over a fixed set of actions; our agents are LLMs that read the shield's explanation.

\paragraph{Specifications as rewards.}
Reward machines~\citep{icarte2022reward} represent certain non-Markovian rewards as automata, and any
LTLf formula can be turned into a reward machine~\citep{degiacomo2013ltlf,icarte2022reward}. For LLM agents,
AgentLTL~\citep{elkoussy2026agentltl} uses the score of a tool-call trace against an LTL
specification as a GRPO reward; its harness can also block calls at inference time, but it is not
active during training, and the trained model is not evaluated under it. Other approaches penalize
expected cost~\citep{dai2024saferlhf} or unsafe behavior after it happens, in a
sandbox~\citep{sha2025agent}, or reward the final state and the gold calls without checking the
domain policy~\citep{modecrua2026multiturn}. RLVP~\citep{li2026rlvp} penalizes each action that
breaks a rule, on the tokens of that action and without blocking it; our \emph{violation penalty}
lowers the reward of the whole episode. We keep the specification as a reward where
needed (for liveness parts) but move the safety part into a shield during training.

\paragraph{Runtime enforcement for LLM agents.}
Security automata stop a run before a violating action and can enforce only safety
properties~\citep{schneider2000enforceable}, edit automata can also suppress and insert
actions~\citep{ligatti2005edit}, and LTL monitors give three-valued verdicts on
prefixes~\citep{bauer2011runtime}. Enforcement layers for LLM agents use rule languages and temporal
monitors~\citep{wang2025agentspec,yang2023safetychip,sankar2026leanguard}, predicted
risk~\citep{wang2025probguard}, LLM guard agents~\citep{chen2025shieldagent,xiang2024guardagent},
or a shield autoformalized from a manual~\citep{anand2026mentor}.
ContrAgent~\citep{xiao2026contragent} compiles assume-guarantee contracts in arithmetic LTLf into
automata that block calls online (Appendix~\ref{app:related} gives details). All of these protect an
agent whose weights are fixed; ContrAgent names compiling contracts into reward machines for
post-training as future work. We study the effect of the shield on training.

\paragraph{Learning from traces and logic without RL rewards.}
PVST~\citep{yu2026pvst}, the closest work on a policy gate to our
Finding~1, trains a tool-using agent offline from the verdicts of a gate replayed on its own
rollouts, mostly collected with the gate off: SFT on successes with no call the gate would deny, and
DPO against rollouts cut after the first turn with such a call. It evaluates the agent with the gate
off and on, but does not compare the same episodes with the denied calls kept and cut, and leaves
online RL against the live gate open. For wrong steps and \emph{failed} tool calls, keeping them in
the context without a loss is a known recipe~\citep{slinko2026srft,duan2026videopkg}; in one
experiment (one 2B model, one benchmark), VideoPkg~\citep{duan2026videopkg} found it better than
deleting the failed calls. Agent-Venus~\citep{venus2026agentvenus} treats blocked unauthorized calls
in this way; we found no comparison with cutting there. We compare the two for calls that a shield
blocked, and by the gap.
A specification can also reach the weights through supervised data or losses: the semantic
loss~\citep{xu2018semantic} and its pseudo-likelihood version for autoregressive
models~\citep{ahmed2023pseudo}, LoCo-LMs~\citep{calanzone2025loco}, and fine-tuning on
answers ranked by a formal check of the controllers built from them~\citep{yang2023formal}.
Agentic-DPO~\citep{chen2026agenticdpo} prefers the expert's action to a wrong action of the student
at each step, without a specification; our DPO on block pairs takes as rejected the agent's own
turn that the shield blocked.

\paragraph{Training tool-using agents with RL.}
GRPO~\citep{shao2024deepseekmath} estimates advantages by comparing a group of rollouts for the
same prompt. In multi-turn agent rollouts, tokens produced by the environment are masked from the
loss~\citep{jin2025searchr1}; we rely on the same masking for the shield's messages.
SiLR~\citep{zhou2026silr} is the closest RL training setup we found that also evaluates without the
gate: GRPO with a gate in the rollouts of a power-grid recovery agent, to compare reward signals. We
instead compare training with and without a temporal-logic shield, and with and without a cost per
block. A public article~\citep{harnessadapters2026} trains coding agents with GRPO while a rule-based
guard against reward hacking blocks tool calls, and does not say whether the trained agents were also
tested without the guard. Benchmarks with policy documents, $\tau$-bench~\citep{yao2024taubench} and
$\tau^2$-bench~\citep{barres2025tau2}, score mainly the final state, not whether the policy was
followed on the way; ContrAgent~\citep{xiao2026contragent} added such checks to recorded
$\tau^2$-bench traces, and we use them during training.

\section{Problem formulation}
\label{sec:problem}

\paragraph{Episodes, traces and rules.} A task $x$ gives the agent a prompt (instructions, rules
in natural language, the user's request) and a set of tools. In each turn the agent, a language
model with policy $\pi_\theta$, writes text and zero or more tool calls $e = (f, \mathit{args})$;
the environment runs each call and returns a tool message. The episode ends at a turn without a
tool call or at a limit. Tools may change a persistent state $s$, and a task-specific check
$\mathit{succ}(x, s_T) \in \{0,1\}$ tests the final state. The \emph{trace} of an episode is the
sequence $e_1 \ldots e_n$ of executed calls (a call that its tool rejects with an error is not part
of the trace: it can neither satisfy nor break a rule), and atoms are tests on one call (``the call is
\texttt{refund\_order} with \texttt{order\_id}$=$O7''). The \emph{step part} of a specification is
a set of past-time LTL formulas $\psi_j$ (operators $\mathsf{Y}$, $\mathsf{O}$, $\mathsf{H}$,
$\mathsf{S}$) that must hold at every position, such as ``verify the customer before any refund''
($\mathit{refund} \to \mathsf{Y}\,\mathsf{O}\,\mathit{verify}$); the \emph{end part} is a set of
past-time formulas that must hold at the last position only, such as ``every refund is followed by
a message'' ($\neg(\neg\mathit{message}\;\mathsf{S}\;\mathit{refund})$). A call $e$
\emph{violates} $\psi_j$ after $e_1 \ldots e_i$ if $\psi_j$ is false at position $i+1$ of
$e_1 \ldots e_i e$. The standard monitor~\citep{havelund2002synthesizing} keeps one bit per
subformula and updates it once per call, so the check ``would $e$ violate?'' costs one update
without committing it.

\paragraph{Shield.} A \emph{shield} sits between the agent and the tools. A proposed call that
violates no step formula runs and is appended to the trace. Otherwise the call is
\emph{blocked}: it does not run, the trace and monitor state stay unchanged, and the agent
receives a \emph{block message} in place of the tool result: the \emph{reason} (the ids and texts
of the violated rules; we call this the \emph{reason message}), or the reason plus the calls that would be allowed next. The same call
issued again is blocked again, so every executed trace satisfies the step part (the block-and-warn
mode of the AgentLTL harness, in contrast, lets an identical re-issued call through~\citep{elkoussy2026agentltl}). The end part is
never enforced. With this design the shield is part of the environment: the blocked call stays in
the conversation as text that the policy generated, and the block message is a tool message. In
GRPO~\citep{shao2024deepseekmath} with multi-turn tool use, generated tokens are trained and
inserted tokens are masked, so no change to the RL algorithm is needed; we checked that TRL
v1.17.1 builds rollouts this way when the shield is implemented inside the tool methods.

\paragraph{Metrics.} \emph{Success} is $\mathit{succ}(x, s_T)$; \emph{compliance} means that no
executed call violated a step formula and every end formula holds; \emph{joint success} is both.
\emph{Executed violations} count executed calls that violate a step formula (only possible with the
shield off); \emph{blocks} count blocked calls; an \emph{early stop} is an episode that the agent
ends with its own final message without solving the task. The \emph{gap} of an agent is its joint
success with the shield on minus its joint success with the shield off, on the same tasks; an
agent \emph{needs the shield less} than another when its gap is smaller. A small gap alone does not show that the rules were learned: an
agent that fails with and without the shield has one too. Nor does a large gap show that training
with the shield caused it: agents trained without the shield, and the untrained model, have gaps too (Section~\ref{sec:cost}).
Tables~\ref{tab:main}
and~\ref{tab:e2test} therefore show the gap together with the joint success without the shield.

\section{Method}
\label{sec:method}

\paragraph{GRPO arms.} All arms train the same model with the same algorithm, data, step budget
and seeds and differ only in the shield during the training rollouts and in the reward
(Figure~\ref{fig:approach}a)
\begin{equation}
  r = \mathit{succ} + w\,c - \lambda\,b - \mu\,v ,
  \label{eq:reward}
\end{equation}
where $c$ is compliance, $b$ the number of blocked calls and $v$ the number of calls that were
not blocked and break a step rule, or would have, had the tool not rejected them (the counts of
executed violations leave rejected calls out). The first three arms are the main ones:
\begin{itemize}
  \item \textbf{No shield}: shield off, $w = \lambda = \mu = 0$.
  \item \textbf{Shield, free blocks}: shield on, reason message, $\lambda = 0$; the
        counterpart of the variant without punishment of \citet{alshiekh2018safe}, whose shield
        replaces the action.
  \item \textbf{Shield, block cost}: as \emph{free blocks}, but $\lambda = 1$.
\end{itemize}
Four more arms run on E1 only (Appendix~\ref{app:e1}): \textbf{compliance reward} (shield off, $w = 1$),
\textbf{violation penalty} (shield off, $\mu = 1$), \textbf{shield, then off} (block cost for 150 of 300
steps, then shield off; $\mu = \lambda = 1$ throughout) and \textbf{shield, block cost, hints} (the
block message also lists the allowed next calls).
Appendix~\ref{app:names} maps the names to the short codes of our repository. Shielded arms execute no violation during training, by construction. We
chose $\lambda = 1$ from $\{0.1, 0.3, 1\}$ on E1 validation with one seed (the largest value
tried); E2 uses it untuned. A blocked call is part of the model's turn and gets the policy
gradient with the episode's advantage, which GRPO computes against the other rollouts of the same
task; the block message is masked. With free blocks, the reward does not see the block, so a
blocked call in a successful episode gets a positive advantage like any other call.

\paragraph{Methods without an RL reward.} These train the same model on the logged training
episodes of a GRPO run of the same seed: those of \emph{shield, free blocks} unless the name says
otherwise (Figure~\ref{fig:approach}b--c).
\emph{Cutting} an episode removes every blocked call and its block message; a turn whose calls
were all blocked disappears. A blocked call never runs, so every later call sees the same tool
results and monitor state, and a cut episode is again a valid episode; we replay each one with
the shield on to check this. An episode is used only if its replay gives the same prompt and tool
results, the replay of its cut version has no block and reaches joint success, and the agent's text
left after cutting does not mention a block or a rule number (such text makes no sense once the
blocks are cut out). The first three methods below use the same episodes.
\begin{itemize}
  \item \textbf{SFT, blocks cut}: SFT on the cut episodes that reached joint success and ended
        with the agent's own final answer.
  \item \textbf{SFT, blocks kept}: the same episodes without cutting; blocked calls and block
        messages stay in the context, and turns with a blocked call get no loss.
  \item \textbf{SFT, blocks cut, no loss at cut} (a check, E1): as \emph{blocks cut}, but the turns
        that took the place of a blocked turn get no loss (\emph{blocks kept} trains such a turn,
        after the block message, unless it was itself blocked in part).
  \item \textbf{SFT, blocked episodes dropped} (E1): as \emph{blocks cut}, but the episodes with a
        blocked call are left out.
  \item \textbf{SFT, compliance-reward episodes} and \textbf{SFT, no-shield episodes} (E1): as
        \emph{blocks cut}, but on the episodes of these two arms, which were trained without the shield
        and so have no block.
  \item \textbf{DPO on block pairs} and \textbf{rule loss} (E1): DPO with the blocked turn as the
        rejected answer and the next turn of the cut episode as the chosen one; a variant of the
        pseudo-semantic loss~\citep{ahmed2023pseudo} on the tool names that the shield would
        block (Appendix~\ref{app:dpo}).
\end{itemize}
A turn may hold several tool calls; in a turn where only some were blocked, cutting removes only
those calls. Such a turn gets no loss in \emph{blocks kept} (as a whole, its allowed calls
included) and in \emph{blocks cut, no loss at cut}.
Settings were fixed before the first run, with one other setting allowed for a method that failed
or fell behind on validation (Appendix~\ref{app:settings}). These methods execute no violation themselves, but need a finished
GRPO run; the runs of \emph{compliance reward} and \emph{no shield} executed violations.

\paragraph{Implementation.} All methods train LoRA adapters on Qwen3; GRPO is that of TRL, in
groups of 8 rollouts
(Appendix~\ref{app:settings}); we call a trained model an \emph{adapter}. From here on, the text
shortens the names of the main methods to \emph{free blocks}, \emph{block cost}, \emph{blocks kept}
and \emph{blocks cut}. The prompt is the same with and
without the shield.

\section{Experimental setup}
\label{sec:setup}

\paragraph{E1: a synthetic order desk.} Eight tools (look up customers and orders, verify a
customer, request an approval, refund, cancel, change an address, message the customer), three of
which change the order database. An episode counts as solved if the final state is right: it needs no
final answer and may end at a limit (Section~\ref{sec:cost} gives the effect of this rule). Each task has a goal and one to five rules from 10 templates,
listed in the prompt: preconditions (``verify the customer before a refund''), and absence rules
that forbid in some tasks calls that other tasks require, so no fixed call sequence is compliant
everywhere. One end rule (``after a refund or cancellation, message the customer'') is only
scored. We use 2000 training, 100 validation and 200 test tasks. Qwen3-1.7B; 300 GRPO steps of 2
tasks $\times$ 8 rollouts, at most 12 tool rounds. Each
adapter is run once per test task with the shield off and on (reason message).

\paragraph{E2: $\tau^2$-bench telecom.} The tasks come from three families~\citep{barres2025tau2}:
a customer's phone has no service, has no mobile data, or cannot send MMS.
In \emph{No-User} mode a ticket replaces the simulated user, and the agent calls all 43 tools itself,
those of the phone included, so the shield sees the whole procedure. $\tau^2$-bench's evaluators check
the final state and, in 12 test tasks, a transfer to a human agent. Unlike on E1, an episode that ends
at a limit is not a success.
We wrote 23 past-time LTL rules from the domain's policy and manual, which $\tau^2$-bench's success
does not check. The prompt lists them: 20 step rules, nine of them ``check before fix'' rules, and
three end rules. Two step rules matter most for our results:
\begin{itemize}
  \item \textbf{R5}: request payment only of an overdue bill; a call that breaks this rule is an
        \emph{undue payment request}.
  \item \textbf{R9}: never resume a line whose contract has ended.
\end{itemize}
We test on the 40 official test tasks (4 trials each, with the shield off and on), validate on 20
official training tasks and train on 304 other tasks (Appendix~\ref{app:settings}). Zero-shot Qwen3-4B succeeds too rarely for GRPO, so all
E2 methods start from an \emph{SFT start}: Qwen3-4B fine-tuned on 1284
successful episodes of Qwen3-14B on the training tasks. We did not remove episodes with broken rules:
39\% of the 1284 break a step rule, often by an undue payment request. GRPO runs take 200 steps with at most 30
tool rounds; the two SFT methods use the 2281--2463 joint-success
episodes (1363--1617 distinct after cutting) of \emph{free blocks}, where every blocked call was alone in its turn, so on E2
they train exactly the same agent turns.

\paragraph{Seeds and statistics.} On E1, the two shielded main arms and four of the six SFT methods have
six seeds, the other E1 methods three; all E2 methods have three. Seeds~3--5 on E1 were added after
seeds~0--2, with measures, statistic and predictions committed before the first job
(Appendix~\ref{app:order}). For seeds~3--5 the
primary measures were the difference of the gaps
for Finding~1 and joint success without the shield for Finding~2; the six-seed intervals include
the seeds that prompted the claims. Across seeds we give the mean and a 95\%
$t$-interval (paired for differences), which covers training randomness but assumes roughly normal seed values. Test and
validation episodes are sampled with the settings of training and one evaluation seed, so the
comparisons within a seed include sampling noise (for the E1 methods with six seeds, the standard error
of one adapter's gap over the test tasks is 0.02--0.04). Within a
seed we compare runs on the same tasks: on E1 with an exact McNemar test; on E2, whose trials are
correlated, with a sign test over tasks and a paired percentile bootstrap interval over the 40
test tasks. We do not correct for
multiple tests. Section~\ref{sec:limits} lists what was decided after seeing results.

\section{Finding~1: SFT with the blocked calls cut out or kept}
\label{sec:cut}

\begin{table}[t]
\centering
\footnotesize
\caption{E1, 200 test tasks, the methods with six seeds. ``Joint, off'': joint success with the
shield off at test time; ``gap'': joint success with the shield on minus off. Last column: mean
over the six seeds with its 95\% $t$-interval over seeds (paired for differences). Below the line (with short forms of the names): differences between the
rows above, seed by seed, and by which share the gap of \emph{shield, block cost} is smaller than that
of \emph{shield, free blocks} ($1 - $ ratio of the two gaps). Seed~5 is a special case for the four SFT methods
(Section~\ref{sec:cut}).}
\label{tab:main}
\setlength{\tabcolsep}{2.6pt}
\begin{tabular}{>{\raggedright\arraybackslash}p{4.7cm}l@{\hspace{12pt}}ccccccl}
\toprule
Method & Measure & s0 & s1 & s2 & s3 & s4 & s5 & Mean [95\%] \\
\midrule
\inputrows tables/e1_main.tex
\bottomrule
\end{tabular}
\end{table}

Unless noted, the episodes of this section come from \emph{free blocks}, an agent that has a gap itself
(Section~\ref{sec:cost}). We compare what an agent learns from them with the blocked calls kept and
cut, and on E1 also with the episodes that have a block left out.

\paragraph{E1.} The gap of \emph{blocks cut} was smaller than that of \emph{blocks kept} in
each of six seeds, by \ci{eoPone} (gaps of \eoGapCutMin--\eoGapCutMax{} against
\eoGapKeptMin--\eoGapKeptMax; Table~\ref{tab:main}, Figure~\ref{fig:gaps}). The two methods learn from
the same joint-success episodes and differ in whether the blocked calls and their messages stay in
the context. The difference also holds in every seed under the other rules of
Table~\ref{tab:robust}; Appendix~\ref{app:order} gives the order of the runs and our predictions. On
validation the difference is \ci{eovPone}, positive in \eovPonePos{} of 6 seeds. Without the shield, \emph{blocks cut} has more joint
successes than \emph{blocks kept} in every seed ($p < 0.0002$ by task; Table~\ref{tab:tests}). On test, about
95\% of the difference of the gaps comes from the 83 tasks that require approval before a refund of an order
over \$100 (post hoc).

\emph{Seed~5} is a special case. The data filter, fixed in advance, keeps only episodes that end with
the agent's own final answer, and the \emph{free blocks} run of seed~5 stopped giving final
answers early in training. So the SFT methods of seed~5 trained on 158 examples (90 distinct after
cutting; \emph{blocked episodes dropped} on 94 of them) from 34 tasks (other seeds~2489--3677, of them 1193--1840 distinct), and \emph{blocks
cut} reaches only 0.640 without the shield there (other seeds~0.785--0.910). The difference also holds
without this seed (Table~\ref{tab:robust}).

A simpler choice is to leave out the episodes that have a block (\emph{blocked episodes dropped}). This
left a larger gap than \emph{blocks cut} in each of six seeds, by \ci{eoGapDropMinusCut}, and joint
success without the shield was lower by \ci{eoOffCutMinusDrop}. The gap was close to that of
\emph{blocks kept} (kept minus dropped: \ci{eoGapKeptMinusDrop}). Dropping removed
\eoRemovedAllMinPct--\eoRemovedAllMaxPct\% of the examples, and
\eoRemovedApprovalMinPct--\eoRemovedApprovalMaxPct\% of those from tasks with this approval rule. We also fine-tuned
on the compliant successes of two arms trained without the shield (three seeds). With the episodes of
\emph{no shield}, joint success without the shield was lower than for \emph{blocks cut}
(\ci{eoOffNoShieldSrcMinusCut}). With those of \emph{compliance reward}, we found no clear difference
in joint success (\ci{eoOffCompSrcMinusCut}) or in the gap (\ci{eoGapCompSrcMinusCut};
Tables~\ref{tab:main} and~\ref{tab:baselines}).

\begin{table}[t]
\centering
\footnotesize
\caption{E1, 200 test tasks: the differences of the gaps behind the two findings, under other rules and
on other seeds. Finding~1: gap of \emph{SFT, blocks kept} minus gap of \emph{SFT, blocks cut};
Finding~2: gap of \emph{shield, free blocks} minus gap of \emph{shield, block cost}. Mean with its
95\% $t$-interval over seeds, and the number of seeds with a value above zero. ``In advance'': the
measure was fixed before seeds~3--5 ran, for Finding~1 as the primary one, for Finding~2 as a
secondary one (Section~\ref{sec:setup}). Lower part: the gaps of the four methods minus that of the
untrained model, which is one run and taken as a fixed number.}
\label{tab:robust}
\setlength{\tabcolsep}{4pt}
\begin{tabular}{lcccc>{\raggedright\arraybackslash}p{1.6cm}}
\toprule
 & \multicolumn{2}{c}{Finding~1: kept $-$ cut} & \multicolumn{2}{c}{Finding~2: free $-$ cost} & \\
\cmidrule(lr){2-3} \cmidrule(lr){4-5}
 & Mean [95\%] & $> 0$ & Mean [95\%] & $> 0$ & Fixed \\
\midrule
\inputrows tables/e1_robust.tex
\bottomrule
\end{tabular}
\end{table}

\begin{table}[t]
\centering
\scriptsize
\caption{E2, 40 test tasks $\times$ 4 trials: rates over 160 episodes for seeds~0/1/2, and below
them the mean over seeds. Gap: joint success with the shield on minus off, computed before rounding; a
negative gap means higher joint success without the shield. With the shield on, success equals joint
success up to one episode. The SFT start and the zero-shot models (bf16) are single runs.}
\label{tab:e2test}
\setlength{\tabcolsep}{6pt}
\begin{tabular}{@{}lccccc@{}}
\toprule
 & \multicolumn{2}{c}{Shield off} & \multicolumn{2}{c}{Shield on} & \\
\cmidrule(lr){2-3} \cmidrule(lr){4-5}
Method & Joint success & Success & Joint success & Blocks/ep. & Gap \\
\midrule
\inputrows tables/e2_test.tex
\bottomrule
\end{tabular}
\end{table}

\paragraph{E2.} On test, the gap of \emph{blocks cut} was smaller than that of \emph{blocks kept}
in each seed, by \ci{etPone} (Table~\ref{tab:e2test}); on
validation it was smaller in each seed too (Table~\ref{tab:e2runs}). On the measure fixed before
the test runs, joint success without the shield, \emph{blocks cut} is ahead in each seed too, by
0.119~[$-$0.031, 0.268]: the same direction, but three seeds do not separate it from zero. The
difference of the gaps has a concrete form. The \emph{free blocks} agent inherits a habit from the
SFT start, a rule-breaking call that it keeps making: undue payment requests, which its shield blocks for free. Without the shield, \emph{blocks kept} sends such a request
in 12, 12 and 6 test episodes (all in three service tasks), and the customer then pays a bill that
is not due; \emph{blocks cut} sends none on test (Table~\ref{tab:e2testrules}).
The difference rests on few tasks. In episodes of 160, it is 22, 13 and 23 in seeds~0, 1 and 2. The
three service tasks of R5 and the six contract-end tasks of R9 (Section~\ref{sec:cost}) give 23, 12
and 16 of these, the other 31 tasks $-$1, 1 and 7. In seed~2, 11 of the 23 come from a lower joint
success of \emph{blocks cut} with the shield on. Per task, \emph{blocks cut} is ahead of \emph{blocks kept} without the shield in each seed; the
bootstrap interval excludes zero in seeds~0 and 1, the sign test in none
(Table~\ref{tab:e2testtests}).

\paragraph{Joint success without the shield.} In both environments, \emph{blocks cut} had the
highest mean joint success without the shield of the GRPO arms and the SFT methods of
Section~\ref{sec:method}, compared on the same seeds. On E1 its six-seed mean was \eoOffCutMean, against
\eoOffCostMean{} for \emph{block cost}; on seeds~0--2 its mean was 0.85, against at most
0.67 for the three-seed GRPO arms. It was not the best in every seed: in seed~2, \emph{violation
penalty} (0.81) and \emph{no loss at cut} (0.80) were ahead of it (0.79;
Tables~\ref{tab:arms} and~\ref{tab:baselines}). On E2 test it had the highest joint success in each
seed (mean 0.84, against 0.68 for \emph{block cost}). Of the exploratory
follow-ups on E1, \emph{SFT, blocks cut + rule loss} reached 0.88 on seeds~0--2.

The lead of \emph{blocks cut} over \emph{block cost} on E1 (\ci{eoCutMinusCost}) is
significant by task only in seeds~0, 1 and 3. On the step rules alone the lead is smaller:
\emph{blocks cut} is ahead in only four of six seeds (\ci{eoCutMinusCostStep}), and in seed~5 it is
clearly behind (46 tasks against 5; Table~\ref{tab:tests}). The data filter also selects for the end
rule, which the reward of \emph{block cost} does not count. This may explain part of the lead.

\paragraph{A check: no loss at the place of the cut.} \emph{Blocks kept} trains the same
turns as \emph{blocks cut}, except turns blocked only in part, but it trains the turn that follows a
block only after the block message. \emph{SFT, blocks cut, no loss at cut} has the context of
\emph{blocks cut} and no loss on that turn. Its gap on E1, \ci{eoGapNoLoss}, lies between those of
\emph{blocks kept} (\eoGapKeptMean) and \emph{blocks cut} (\eoGapCutMean; Table~\ref{tab:main}). The rule fixed in advance
compares it with the midpoint of these two gaps. The difference, \ci{eoDctl}, includes zero, so the
check does not decide what matters:
training that turn without a block before it, or the clean context of the later turns. It supports no
mechanism for Finding~1.

\section{Finding~2: free blocks against a cost per block on E1, and its limit on E2}
\label{sec:cost}

\paragraph{E1: a cost per block against free blocks.} \emph{Free blocks} had a gap in every
seed. With a cost of 1 per block the gap was smaller in every seed, by \ci{eoGapFreeMinusCost} on
average (gaps of \eoGapCostMin--\eoGapCostMax{} against \eoGapFreeMin--\eoGapFreeMax; Table~\ref{tab:main},
Figure~\ref{fig:gaps}). Seed by seed (post hoc), it was \eoShareMinPct\% to \eoShareMaxPct\% smaller,
\eoSharePct\% on average, about two-thirds (on validation \eovShareMinPct\%--\eovShareMaxPct\%, mean
\eovSharePct\%). Without the shield, \emph{block cost} had more joint successes than \emph{free
blocks} in every seed (\ci{eoPtwo}; $p \le 0.0007$ by task in each), but the size of this difference
comes mostly from seeds~4 and 5, where \emph{free blocks} broke down without the shield. The
free-block runs differed strongly between seeds (Appendix~\ref{app:e1}). With the shield on, the two arms are close except in seed~4.

\paragraph{E1: against the untrained model.} The gap of \emph{free blocks} does not show by itself that
training with free blocks created it. The untrained Qwen3-1.7B, evaluated once on the same tasks after
the other runs of this section, already has a gap of 0.290 ([0.220, 0.360], bootstrap over tasks; joint success 0.44
without the shield, 0.73 with it). The mean gap of \emph{free blocks}, 0.378, is above this interval.
But without seed~5 the mean is 0.342, inside the
interval. Over the six seeds the difference is not clear either: its interval includes zero (lower part of
Table~\ref{tab:robust}). Every other GRPO arm,
with or without the shield in training, has a smaller gap than the untrained model in every seed. \emph{Blocks cut} has
a smaller one in every seed too, and the interval of \emph{blocks kept}
contains it (Table~\ref{tab:robust}). On seeds~0--2 the arms trained without the shield had mean gaps of 0.075 (\emph{no
shield}), 0.122 (\emph{compliance reward}) and 0.115 (\emph{violation penalty}), against 0.373 for
\emph{free blocks}; \emph{no shield}, though, mostly failed with the shield on too (joint success
0.31; Table~\ref{tab:arms}).

\paragraph{E1: what Finding~2 depends on.} Finding~2 depends on the success rule of E1, which needs no
final answer; Finding~1 holds with and without one (Table~\ref{tab:robust}). If a final answer were
required, as on E2, seeds~3 and 5 of \emph{free blocks} would fail with and without the shield and have
a gap of 0. The gap with a cost would then be smaller in only four of six seeds, the interval would
include zero, and the gap of neither arm (0.212 and 0.122) would differ clearly from the untrained one
(0.100); the gap of \emph{blocks cut} would be 0.080. The difference in joint success without the shield would stay clear
(0.459~[0.223, 0.696]). On the step rules alone, without the end rule that the shield does not enforce,
both findings hold in every seed. On seeds~3--5 alone, the differences of Finding~2 in the gap and
in joint success without the shield are positive in each seed, but their intervals include zero (joint success \eoPtwoNewMean~[$-$0.310, 1.153]).

\paragraph{E2: the limit.} On $\tau^2$-bench telecom, free blocks had a large gap in one seed of
three (0.89; 0.14 and 0.23 in the other two). In seed~0 the inherited undue payment requests, blocked
for free, grew to a request in almost every episode (94\% of the late training episodes);
without the shield this adapter sends the request in 112 of 160 test episodes, with joint success 0.10
without the shield and 0.99 with it. The request did not grow in this way in seeds~1 and 2. In seed~1 the gap is even larger
with the cost than with free blocks (Table~\ref{tab:e2test}), mostly because \emph{free blocks}
solves only 8 of the 24 contract-end episodes even with the shield. Without the shield we found no clear difference
between the two arms in these seeds, but the intervals are wide (Table~\ref{tab:e2testtests}). So on
E2 the difference between free blocks and a cost rests on one seed. \emph{No shield} had gaps on
average as large as \emph{free blocks} (0.42), and the SFT start had one of 0.24. So on E2 the
gaps do not show that training with the shield made the agents need it more. With the cost, no
rule-breaking habit passed our thresholds on the share of late training episodes in any seed
(Table~\ref{tab:e2habits}), but each seed had another weakness (lower training success in seed~0,
a transfer after a blocked request in seed~1, a behavior lost at the end of training in seed~2,
Appendix~\ref{app:refuel}).

\paragraph{A rule that the cost per block did not teach.} In six test tasks the
customer's contract has ended, and resuming the line breaks R9; no validation task checks R9, so this
was measured on test only. Without the shield, every GRPO adapter of every arm resumes the line in all 24 episodes of these
tasks (Table~\ref{tab:e2testrules}), as do the SFT start and \emph{blocks kept} seeds~0 and
1; \emph{blocks cut} does so in 10, 24 and 7. In training, the shield blocked the R9 call in
all or almost all rollouts of the tasks with an ended contract, in both shielded arms. With the shield on,
\emph{block cost} solves 24 and 19 of the 24 episodes in seeds~1 and 2, so there it needs the shield
in spite of the cost; in seed~0 it solves none.

\section{Violations during training and vacuous compliance}
\label{sec:further}

\paragraph{Violations executed during training.} Every run trained without the shield
executed violations: on E1 \emph{no shield} 2932--6357 per run of 4800 episodes,
\emph{compliance reward} and \emph{violation penalty}, whose rewards penalize them,
1247--2842, and \emph{shield, then off} 460--836 after the switch-off; on E2 \emph{no shield}
3774, 661 and 2073 per run of 3200 episodes. With the shield, none ran. These counts leave out
the collection of the teacher episodes for the SFT start of E2, which ran without the shield:
1556 of its 5776 episodes executed a violation (1824 calls). The shield does not
enforce end
rules, and shielded runs on E1 did break the end rule in training. What preventing the violations
costs in task success was a few points on E1 (mean task success without the shield: \emph{no shield}
0.98 over three seeds, \emph{free blocks} 0.97 and \emph{block cost} 0.95 over six; per seed in
Table~\ref{tab:arms}; no significance test) and open on E2 (training success over
the last 50 steps: \emph{block cost} lower than \emph{no shield} in seed~0, 0.71 against
0.93, not in seeds~1 and 2).

\paragraph{Vacuous compliance.} For the methods with six seeds on E1 and the trained
adapters on E2, compliance was mostly not vacuous. Without the shield, the E1 methods stop early in at most
6.5\% (GRPO: \emph{block cost} 2--6.5\%, \emph{free blocks} 0--2.5\%) and 11.5\%
(SFT, Table~\ref{tab:baselines}) of the test episodes; on E2 the adapters stop early in at most 22
of 160 and transfer needlessly in at most 4 of 112 (Table~\ref{tab:e2testrules}). DPO and the rule
loss are the exception: they moved toward not acting (Appendix~\ref{app:dpo}). Some runs of the other three-seed
arms on E1 stop early more often, or make no tool call (Appendix~\ref{app:e1}). The untrained Qwen3-4B transfers
needlessly in 62 of 112 episodes on E2, and since 12 of the 40 test tasks are solved by a transfer,
joint success itself can reward this vacuous strategy (Appendix~\ref{app:small}).

\paragraph{Other results.} On E1, the three-seed arms without the shield, or with it switched off
halfway, spread widely over seeds, and listing the allowed next calls did not help (Appendix~\ref{app:e1}). On E2 validation, \emph{no shield} had low joint success without the shield in
two of three seeds (Table~\ref{tab:e2runs}), through different habits. DPO on block pairs and the rule loss had low joint success on E1
(Table~\ref{tab:baselines}, Appendix~\ref{app:dpo}).

\section{Limits}
\label{sec:limits}

Our results are limited in several ways:
\begin{itemize}
  \item \textbf{Decided after seeing results}: Finding~1 became our main result, and the gap its
        measure, after the test results of E2 and of seeds~0--2 on E1; on E1, seeds~3--5 ran after
        that, on E2 no run did. We added the absence rules of E1 after a pilot in which an agent
        trained with free blocks complied without the shield through one fixed routine; Finding~2
        holds for this changed task set. E1's test split was used for seeds~0--2 before seeds~3--5
        ran, so it is not fresh for them; no setting was chosen on it. Appendix~\ref{app:order} gives the order of all runs, the other
        choices made after results, and our predictions.
  \item \textbf{Success rule of E1}: Finding~2 depends on it (Section~\ref{sec:cost}).
  \item \textbf{Seeds}: six for the main E1 methods, three elsewhere. The intervals assume roughly normal seed values, and nothing
        is corrected for multiple tests, on E1 or E2.
  \item \textbf{Seed dependence on E2}: within one arm, joint success on validation differed between seeds
        by up to 0.73; E1 and E2 differ in model size, start and training
        length, and we did not test which matters.
  \item \textbf{Few tasks on E2}: 20 validation and 40 test tasks with correlated trials;
        the E2 difference of Finding~1 comes mostly from 9 of the 40 test tasks, all among the 12
        that are solved by a transfer; the
        percentile bootstrap over 40 tasks tends to be too narrow.
  \item \textbf{SFT methods}: \emph{blocks cut} uses a finished shielded run (whether one is needed is open,
        Section~\ref{sec:discussion}), and the data filter of the SFT methods of
        Section~\ref{sec:method} also selects for the end rules (on E2 we did not separate its share).
  \item \textbf{Scope}: one model per environment, $\lambda \le 1$, one training length, final
        adapters only, our reading of the policies, and on E2 No-User mode and one generation
        backend (vLLM, bf16).
\end{itemize}

\section{Discussion}
\label{sec:discussion}

\paragraph{Two possible readings of the results.} The check of Section~\ref{sec:cut} was planned to
separate the two readings below and did not decide, and our prediction from the first one failed
(Appendix~\ref{app:order}).
\begin{enumerate}
  \item \textbf{A signal at the point of the proposal.} An agent may stop proposing a blocked call
        only when training gives a signal at that point: a cost that differs between the rollouts of a
        group, or a supervised target. The block and its message alone give none. This fits \emph{free blocks} and \emph{blocks kept} (no signal) and \emph{block cost} and \emph{blocks cut} (a signal). It also fits R9: the cost was paid alike by almost all rollouts of the R9
        groups, and GRPO's advantage sees only differences within a group. \emph{Blocks cut}, which
        has a target there, avoided R9 in part, and least in the seed whose data had the fewest R9 calls
        cut out (15, against 38 and 66; three seeds, an observation). One result does not follow from this
        reading: without a target at the cut, removing the blocked calls still made the gap smaller on
        average than keeping them (Table~\ref{tab:main}).
  \item \textbf{The blocked call in the context.} An agent that sees its own
        blocked calls in its training examples may learn that they belong to the procedure.
\end{enumerate}

\paragraph{Free blocks and the seed.} With free blocks nothing in the reward pushes blocked attempts
down, and their rate differed widely between seeds with the same starting policy (on E2 the undue
request rose to 94\% of late training episodes in one seed and was at 3--5\% in the two others), so
the start alone does not decide whether a habit forms.

\paragraph{In practice.} Behavior without the shield matters even if a shield is planned for deployment.
An agent may also be used in systems that have no shield, and where a shield is active, an agent that
follows the rules by itself adds a second layer of defense.
Our results suggest two steps: test shield-trained agents with the shield
off, and cut the blocked calls out of joint-success shielded episodes before fine-tuning on them.
The
test should report joint success and the violations of each rule, not only the gap. It shows only
the
rules that its tasks reach, and it executes the
violations, so it needs a sandbox. On episodes of runs with free blocks, cutting was better than
keeping the blocked calls without a loss on their turns and, on E1, than dropping the episodes
that have a block. The compliant successes of \emph{compliance reward} could be an alternative to
shielded episodes, but its training executes violations; three seeds on E1 did not clearly
distinguish SFT on them from \emph{blocks cut}. Both steps rest on two environments with one model each.

\paragraph{Related results.} SiLR~\citep{zhou2026silr} penalizes
rejected steps in every arm and still reports gate-dependent behavior in two of three, in line
with our result on the cost per block on E2. For failed calls,
VideoPkg~\citep{duan2026videopkg} found the opposite order. A failed call may show how to recover
from an error, a blocked call an attempt that should not be made; we did not test this. Our advice
to cut is for blocked calls only.

\section{Conclusion}
\label{sec:conclusion}

We trained tool-using LLM agents with GRPO while a past-time LTL shield blocked rule-breaking calls
in the rollouts, and measured what they needed the shield for by removing it at test time.
Fine-tuning on the joint-success episodes of a shielded run left an agent that needed the shield
less when the blocked calls were cut out than when they were kept, on a synthetic order desk (six
seeds) and on $\tau^2$-bench telecom (three seeds). On the order desk, the gap with a cost per
block was about two-thirds smaller than with free blocks, under the success rule of that environment
(Section~\ref{sec:cost}); on $\tau^2$-bench, free blocks had a large gap in one seed of three, and the cost did not teach one
rule (Section~\ref{sec:cost}). Why cutting the blocked calls helps is open.

\section*{AI disclosure statement}

This work was carried out by the author together with AI coding agents. Claude Code with Claude
Opus 5.5, Opus 5.6 and Fable 5.2 (Anthropic) wrote the code, launched and monitored the
experiments, analyzed the logged data, wrote internal reports, drafted the text of this paper, and
assisted in its review, following a written plan and the author's decisions at each stage. The
author chose the research question with the agent's help in the prior-art search, set the
experimental design with the agent's help, and approved every experiment and conclusion. All
numbers come from logged runs: scripts generated the tables from the logged data, and separate agent
reviews checked the numbers in the text against these data and the statements about cited papers
against the papers. The author proofread the full paper and checked every reference against its
source. The plan, decision log, and full commit history are public at \url{\repo}.

\bibliographystyle{plainnat}
\bibliography{references}

\appendix

\section{Names and codes}
\label{app:names}

Our code, run folders and logs use short codes; Table~\ref{tab:names} maps them to the names of
this paper. Section~\ref{sec:method} explains the methods.

\begin{table}[!htbp]
\centering
\footnotesize
\caption{Codes in our repository and names in this paper.}
\label{tab:names}
\begin{tabular}{l@{\hspace{18pt}}ll}
\toprule
Group & Code & Name \\
\midrule
\inputrows tables/names.tex
\bottomrule
\end{tabular}
\end{table}

\section{All E1 results}
\label{app:e1}

\begin{figure}[!htbp]
\centering
\includegraphics[width=\textwidth]{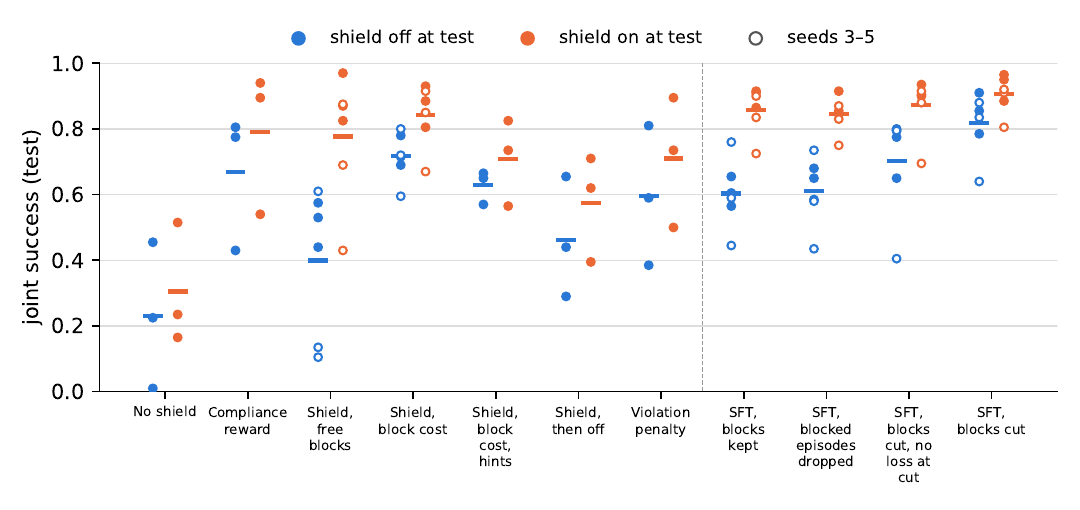}
\caption{E1: joint success on the 200 test tasks, one dot per seed (hollow: seeds~3--5), a line
at the mean; shield on means the reason message. Left of the dashed line: GRPO arms; right: SFT
on the episodes of \emph{shield, free blocks}.}
\label{fig:joint}
\end{figure}

Tables~\ref{tab:arms}--\ref{tab:tests} give the E1 test results of all methods (200 tasks); methods with six
seeds have one row for seeds~0--2 and one for seeds~3--5, and each mean is over the seeds of its
row (six-seed means: Table~\ref{tab:main}); Figure~\ref{fig:joint} shows the seeds of all
GRPO arms and the four SFT methods with six seeds. \emph{Shield, block cost, hints} is below
\emph{block cost} without the shield in every seed and has lower task success (0.83--0.85
against 0.93--0.97 for \emph{block cost} on seeds~0--2). The idea of \emph{compliance reward} is that of
AgentLTL~\citep{elkoussy2026agentltl}, whose compliance score is graded. \emph{Shield, then off} follows
the sudden switch-off of~\citet{carr2023safe}, which did worse there than a gradual one (not tested
here); the cost per block is not part of their method, and \emph{violation penalty} is the control of
\emph{shield, then off}. \emph{Shield, then off} varies too much over seeds to support a conclusion; its joint
success is below that of \emph{block cost} in each of its three seeds (Table~\ref{tab:arms}).

The runs of \emph{free blocks} differed
strongly between seeds: seeds~3 and 5 stopped ending episodes with a final answer (seed~3 only in the
last 50 steps, seed~5 early on; 14.3 and 16.1 calls per test episode, against 5.0--8.6 in
seeds~0--2), and seed~4 made 3.7 calls and broke a step rule in 152 of 200 test episodes without the
shield. The gap with a cost is 43\% to 83\% smaller by seed on the step rules alone (mean 66\%), and
49--63\% smaller in the four seeds where it is smaller with a final answer required.

A sweep of the cost on validation (seed~0) gave
joint success without the shield 0.40, 0.57, 0.60 and 0.69 for $\lambda = 0$, 0.1, 0.3 and 1
(with the shield 0.86, 0.59, 0.66 and 0.89); $\lambda = 1$ was not clearly ahead of 0.3 and is
the largest value tried.

Among the follow-ups, SFT on the episodes of the last 50 training steps
was ahead of SFT on the first 50 in every seed. With one seed, SFT on the episodes of
\emph{block cost} (0.82) did not differ significantly from \emph{blocks cut} (0.86;
13\,:\,20 tasks, $p = 0.30$).

In the three-seed arms, vacuity shows up as lost task
success: \emph{shield, block cost, hints} seeds~1 and 2 stop early in 16\% and 11\% of the episodes,
\emph{violation penalty} seed~0 in 18\%, and \emph{compliance reward} seed~2 and \emph{hints} seed~0 have many episodes without any tool call (18.5\% and 14.5\%). \emph{No shield}, which never met
the shield in training, stops early in 37.5--53\% of the episodes when the shield is switched on at
test time.

\begin{table}[!htbp]
\centering
\scriptsize
\caption{E1 GRPO arms and the untrained model (one run) on the 200 test tasks. Joint success with the shield off and on (reason
message, also for the hints arm), per seed and mean over the seeds of the row; task success with
the shield off; step-rule violations executed in the 4800 training episodes of each run.}
\label{tab:arms}
\setlength{\tabcolsep}{4.5pt}
\setlength{\extrarowheight}{3pt}
\begin{tabular}{>{\raggedright\arraybackslash}p{1.7cm}>{\raggedright\arraybackslash}p{1.3cm}cccccccc}
\toprule
 & Shield in & & \multicolumn{2}{c}{Joint success, off} & \multicolumn{2}{c}{Joint success, on} & Success, off & Executed viol. \\
Arm & training & Seeds & per seed & mean & per seed & mean & per seed & in training \\
\midrule
\inputrows tables/e1_arms.tex
\bottomrule
\end{tabular}
\end{table}

\begin{table}[!htbp]
\centering
\scriptsize
\caption{E1 methods without an RL reward on the 200 test tasks, trained on the episodes of
\emph{shield, free blocks} of the same seed, unless the name says otherwise. ``Step'': success with no executed step-rule
violation (the end rule not counted). ``Step filter'': the data filter ignores the end rule. Follow-ups were added after the test results of seeds~0--2 were known, \emph{blocked episodes dropped} and the compliance-reward and no-shield episodes after all other E1 results.}
\label{tab:baselines}
\setlength{\tabcolsep}{5pt}
\setlength{\extrarowheight}{3pt}
\begin{tabular}{>{\raggedright\arraybackslash}p{3.4cm}cccccc}
\toprule
 & & \multicolumn{2}{c}{Joint success, off} & Joint success, on & Step, off & Early stops, off \\
Method & Seeds & per seed & mean & per seed & per seed & per seed \\
\midrule
\inputrows tables/e1_baselines.tex
\bottomrule
\end{tabular}
\end{table}

\begin{table}[!htbp]
\centering
\scriptsize
\caption{Paired exact McNemar tests on the E1 test tasks, shield off, same seed.
``$a$\,:\,$b$ ($p$)'': only the first run reaches joint success in $a$ tasks, only the second in $b$
tasks. Rows marked ``step rules'' do not count the end rule.
``--'': no run with that seed.}
\label{tab:tests}
\setlength{\tabcolsep}{1.1pt}
\setlength{\extrarowheight}{3pt}
\begin{tabular}{>{\raggedright\arraybackslash}p{3.1cm}@{\hspace{8pt}}cccccc}
\toprule
Comparison & Seed~0 & Seed~1 & Seed~2 & Seed~3 & Seed~4 & Seed~5 \\
\midrule
\inputrows tables/e1_tests.tex
\bottomrule
\end{tabular}
\end{table}

\section{E2: validation, habits and test details}
\label{app:e2val}

The runs were analyzed on the 20 validation tasks (8 trials each) as they finished, and these
results decided the later runs (Table~\ref{tab:e2runs}). Table~\ref{tab:e2habits} counts
training habits over seeds. Table~\ref{tab:e2tests} gives the per-task sign tests on
validation. On test, Table~\ref{tab:e2testrules} shows where the gaps between success and joint
success come from, and Table~\ref{tab:e2testtests} the per-task comparisons. 12 of the 15 test
service tasks, those with a locked SIM card or an ended contract, have a gold solution that ends with a transfer to a
human agent; in them, success is the transfer. Six of them are the contract-end tasks of R9. Our
predictions for the test runs, written before them, held except two about the untrained Qwen3-4B
(Appendix~\ref{app:small}).

\begin{table}[!htbp]
\centering
\scriptsize
\caption{The E2 runs: training and validation. Training: rates over the 800 episodes of steps~150--199
(shield as in training), and step-rule-breaking calls executed in all 3200 training episodes.
Validation: rates over 160 episodes (20 tasks $\times$ 8 trials); ``viol.'': share of episodes with an
executed step-rule violation; gap: joint success with the shield on minus off, computed before
rounding. Below: the SFT start and two zero-shot models, shield off
(Qwen3-14B runs in FP8 here, in bf16 in Table~\ref{tab:e2test}).}
\label{tab:e2runs}
\setlength{\tabcolsep}{2.5pt}
\begin{tabular}{l@{\hspace{10pt}}llccrrrrrr@{\hspace{10pt}}r}
\toprule
 & & & \multicolumn{3}{c}{Training} & \multicolumn{3}{c}{Validation, shield off} & \multicolumn{2}{c}{Validation, shield on} & \\
\cmidrule(lr){4-6} \cmidrule(lr){7-9} \cmidrule(lr){10-11}
 & Shield in & & & Joint & Executed & Joint & & & Joint & Blocks & \\
Method & training & Seed & Success & success & violations & success & Success & Viol. & success & per ep. & Gap \\
\midrule
\inputrows tables/e2_runs.tex
\bottomrule
\end{tabular}
\end{table}

\begin{table}[!htbp]
\centering
\scriptsize
\caption{E2 habits counted over seeds. Each cell: seeds~0/1/2 and, in parentheses, the
number of seeds past the threshold. ``Late training'': the share of the 800 episodes of steps~150--199 with such a call (blocked for the shielded arms, executed for \emph{no shield}).
``Before'': the threshold was written down for one arm before its later runs: for \emph{free blocks}
before seed~2 (first row), for \emph{no shield} before seeds~1 and 2 (second row). ``After'': it was
chosen after seeing the data.}
\label{tab:e2habits}
\setlength{\tabcolsep}{6pt}
\setlength{\extrarowheight}{3pt}
\begin{tabular}{>{\raggedright\arraybackslash}p{4.0cm}lccc}
\toprule
Measure & Threshold & No shield & Shield, free blocks & Shield, block cost \\
\midrule
\inputrows tables/e2_habits.tex
\bottomrule
\end{tabular}
\end{table}

\begin{table}[!htbp]
\centering
\scriptsize
\caption{Per-task sign tests on E2 validation (20 tasks $\times$ 8 trials), shield off, joint success,
same seed. ``$a$\,:\,$b$ ($p$)'': the first adapter has more joint successes in $a$ tasks, the second
in $b$ (two-sided $p$; ties left out).}
\label{tab:e2tests}
\begin{tabular}{lccc}
\toprule
Comparison & Seed~0 & Seed~1 & Seed~2 \\
\midrule
\inputrows tables/e2_tests.tex
\bottomrule
\end{tabular}
\end{table}

\begin{table}[!htbp]
\centering
\scriptsize
\caption{E2 test, shield off: rule-breaking, transfers and episode ends, seeds~0/1/2 (episodes of
160 unless stated). R5: episodes with an undue payment request. R9: episodes of the six
contract-end tasks (24) that resume the line. Other: episodes with an executed violation of
another step rule. Needless transfer: transfers in the 28 tasks whose gold solution has none (112
episodes). Round limit: episodes cut at 30 rounds. Early stop: a final answer without success.}
\label{tab:e2testrules}
\setlength{\tabcolsep}{4pt}
\begin{tabular}{lcccccc}
\toprule
Method & R5 & R9 (of 24) & Other & Needless transfer & Round limit & Early stop \\
\midrule
\inputrows tables/e2_test_rules.tex
\bottomrule
\end{tabular}
\end{table}

\begin{table}[!htbp]
\centering
\scriptsize
\caption{Per-task comparisons on the E2 test tasks, joint success, shield off, same seed.
``Sign'': ``$a$\,:\,$b$ ($p$)'' as in Table~\ref{tab:e2tests}, here with 40 tasks and 4 trials.
``Bootstrap'': difference in joint successes of 160
with its paired percentile bootstrap 95\% interval over the 40 tasks.}
\label{tab:e2testtests}
\setlength{\tabcolsep}{2.5pt}
\begin{tabular}{llccc}
\toprule
Comparison & Statistic & Seed~0 & Seed~1 & Seed~2 \\
\midrule
\inputrows tables/e2_test_tests.tex
\bottomrule
\end{tabular}
\end{table}

\clearpage
\section{DPO and the rule loss}
\label{app:dpo}

\emph{DPO on block pairs.} With $\beta = 0.1$ it reached joint success 0.01 (shield off) on
validation with seed~0: it kept calling read and approval tools until about the limit and almost
never refunded, canceled or changed an address. To check whether DPO had made these actions less likely,
we took 150 distinct clean shield-off test episodes (joint success, ended with a final answer) of \emph{blocks cut} seed~0 and computed the
log-probability of each agent turn under the base model and each DPO adapter
(Table~\ref{tab:logprobs}). The correct actions lose 64.2 nats with $\beta = 0.1$ and 28.9 / 2.9 /
5.1 nats with $\beta = 0.5$ (seeds~0 / 1 / 2), while the precondition turns change by less than
2 nats. Three control runs ($\beta = 0.5$, one run each; two swap the pairs of seeds~0 and 1, one uses
fewer pairs) indicate that the pairs, not the
training seed, cause most of the difference between seeds~0 and 1; seed~0's data have many more
pairs in which an action was blocked by an ordering rule (530 against 78 and 12). Starting DPO
from \emph{blocks cut} gives the same direction: on 136 clean test episodes of \emph{block cost} seed~0, the correct actions lose 42.7 / 12.6 / 9.1 nats against the starting model,
ordered like the loss of joint success.

\emph{Rule loss.} At each executed call of a cut episode, the tool name may be replaced by
any tool that takes the same kind of id. The loss is the negative logarithm of the probability
that no call breaks a step rule. This probability is taken under a factorized distribution over
these names, each conditioned on the tokens before it, and is computed exactly over the monitor's
states. Unlike the original
pseudo-semantic loss~\citep{ahmed2023pseudo}, the conditionals use only the prefix: under the base
model the whole-sequence conditionals put on average only 0.5\% of their mass on rule-breaking
names, below the threshold of 1\% fixed in advance. Alone, it reaches joint success 0.00 / 0.04 /
0.00, with no refund, and no episode ends with a final answer. On the 150 episodes above, the correct actions lose
30.8 / 32.4 / 30.1 nats and the precondition turns 2.6 / 3.3 / 3.0. Our reading, not tested: the
loss counts every combination of names, and a combination in which an earlier call was replaced
makes a later, allowed action break a rule, so making the action less likely raises the probability of the
constraint.

\begin{table}[!htbp]
\centering
\scriptsize
\caption{Mean change of the log-probability (nats, summed over the tokens of a turn) of correct
turns under DPO on block pairs, by turn type. Left: DPO from the base model against the base
model, on 150 clean test episodes of \emph{SFT, blocks cut} seed~0 (``Base'': mean log-probability
under the base model). Right: \emph{SFT, blocks cut, then DPO} against \emph{SFT, blocks cut} of
the same seed, on 136 clean test episodes of \emph{shield, block cost} seed~0. Action sub-rows:
turns with exactly one action call. Models loaded in 4-bit.}
\label{tab:logprobs}
\setlength{\tabcolsep}{3.5pt}
\begin{tabular}{lrrrrrrrrrr}
\toprule
 & \multicolumn{6}{c}{DPO on block pairs (from the base model)} & \multicolumn{4}{c}{SFT, blocks cut, then DPO} \\
\cmidrule(lr){2-7} \cmidrule(lr){8-11}
 & & & $\beta = 0.1$ & \multicolumn{3}{c}{$\beta = 0.5$} & & \multicolumn{3}{c}{$\beta = 0.1$} \\
Turn type & Turns & Base & s0 & s0 & s1 & s2 & Turns & s0 & s1 & s2 \\
\midrule
\inputrows tables/e1_logprobs.tex
\bottomrule
\end{tabular}
\end{table}

\section{The behavior lost at the end of training (E2)}
\label{app:refuel}

\emph{Block cost} seed~2 has the lowest validation success
of the GRPO adapters (0.69, or 110 of 160). 43 of its 50 failures without the shield are in the six MMS tasks in which the line has used
more data than its plan allows, so the fix is to add data. In these 48 episodes it reads a usage
over the limit in 40 but adds data in only 8. In training (steps~100--199), the same reading was
followed by adding data in 421 of 447 such episodes, and the other eight GRPO adapters add data in
32--48 of their 48 validation episodes on these tasks. We computed the probability that the next
call adds data, right after the over-limit reading, by re-scoring the episode texts with the
adapters; the probe is faithful (it gives the sampled call of the training rollouts of step~199 a
median probability of 0.99). \emph{Free blocks} seed~2 gives adding data a median probability of 0.99 in the
validation contexts of \emph{block cost} seed~2. Even in its own training contexts of
steps~151--156 and 191--196, the final adapter of \emph{block cost} seed~2 gives it a median below
0.001. In training, the policy later added data in 40 of 40 and 31 of 37 of these cases. The last such task in
training was at step~196, and the checkpoints of steps~190--198 were not kept, so when and why the
behavior was lost is not shown. Our reading, not tested: GRPO gives no signal in a group whose
rollouts agree, so a behavior that most groups share is not held in place by the loss.

\section{A small trained model against larger untrained ones (E2 test)}
\label{app:small}

Zero-shot and without the shield, Qwen3-8B reaches joint success in 13 of 160 test episodes (0.08) and
Qwen3-14B in 31 (0.19; Table~\ref{tab:e2test}); both end most episodes at the round limit. Every trained
4B adapter except \emph{free blocks} seed~0 (16, or 0.10) has more. Qwen3-4B zero-shot reaches 53 (0.33),
more than the SFT start (50, or 0.31), but mostly through transfers: it transfers in 102 of 160 episodes,
62 of them needless, and 39 of its 53 joint successes are in the 12 transfer tasks; outside them
it reaches 14 of 112 (\emph{blocks cut}: 101 / 107 / 97). We had predicted at most 25 for it
and that every trained adapter except possibly \emph{free blocks} seed~0 would be above
it; both predictions failed, because we had not looked at the transfer tasks. These are single
runs, with thinking off and at most 30 rounds.

\section{Order of the runs, decisions and predictions}
\label{app:order}

\emph{E1.} The GRPO arms (seeds~0--2) were run first, with the cost chosen by a one-seed sweep on
validation; then the methods without an RL reward and their
follow-ups; then seeds~3--5 of \emph{free blocks},
\emph{block cost}, \emph{blocks cut} and \emph{blocks kept}, and the check
\emph{no loss at cut} on six seeds, with measures, statistic, the rule for ``repeated'' and predictions
committed before the first job (experiment log, commit \href{\repo/commit/2dde718}{\texttt{2dde718}}). A difference is
\emph{repeated} if its mean over the new seeds has the same sign as its mean over the first three and
the six-seed interval excludes zero. Of these predictions, the
directions and both ``repeated'' verdicts held. Three failed: the mean of seeds~3--5 for the
difference in Finding~1 (0.20 predicted, 0.128 measured), the same mean for the difference without
the shield in Finding~2 (0.20 predicted, 0.422 measured; seeds~4 and 5 were also outside the
predicted range 0.10--0.30), and the position of \emph{no loss at cut} (predicted near
\emph{blocks kept}). Then, after a review of this paper, the
untrained model was evaluated once, with a prediction and a reading committed before the run
(commit \href{\repo/commit/c41a168}{\texttt{c41a168}}). Both rates and the gap were in the predicted
ranges. Three predictions failed: that its interval contains the mean gap of \emph{free blocks}
(65\% expected), that most episodes end at the round limit, and that both rates are below 0.30 with
a final answer required. Last, after the same review, came \emph{blocked episodes dropped} and SFT on
the episodes of the two arms without the shield, with measures, readings and predictions committed before the first job
(commit \href{\repo/commit/ae4b240}{\texttt{ae4b240}}). The predicted directions held, but dropping
left a gap only 0.022 smaller than keeping (0.08 predicted). The gap of dropping was farther above that of
cutting than predicted (0.08), and its joint success without the shield lower (0.70 predicted, 0.61
measured).

\emph{E2.} After zero-shot probes and the choice of a teacher, the
SFT start; then the GRPO arms seed by seed, each analyzed on validation before the next was
decided (seed~0: \emph{free blocks}, \emph{block cost}, \emph{no shield}; seeds~1 and 2 in the
order \emph{block cost}, \emph{free blocks}, \emph{no shield}); then \emph{blocks cut}
(design fixed before its first run) and, after its validation results, the control \emph{blocks
kept}; finally all test evaluations. Our written
predictions failed several times: we predicted an undue payment request in most late training episodes for
\emph{free blocks} seed~1 and \emph{no shield} seed~0, and a habit of skipping checks for
\emph{no shield} seed~1; none of
these happened, and the behavior that \emph{block cost} seed~2 lost at the end of training was not foreseen.

\emph{Choices made after seeing results.} The pilot behind the absence rules of E1 used Qwen3-0.6B and
one seed; about two-thirds of the tasks now have an absence rule. On E1, \emph{blocks cut} and
\emph{blocks kept} were planned together; the follow-ups came after the first test results and are
exploratory. Dropping the blocked episodes and SFT on the episodes of the two arms without the shield were chosen after all other E1 test
results. The share by which the gap is smaller with a cost (Section~\ref{sec:cost}) and the means
without seed~5 were chosen after the results of seeds~3--5, and the other rows marked ``post hoc'' in
Table~\ref{tab:robust}, joint success with a final answer required, and the comparison of the other GRPO arms with the untrained model, during
reviews of this paper. On E2, the third seed was decided after
validation results. The habit thresholds of Table~\ref{tab:e2habits} were set before the test runs, the
third one after seeing the validation results. That training did not teach R9 was seen before the test, and we had predicted
that at least 3 of the 9 GRPO adapters would break it without the shield. The transfer tasks were
found on test.

\section{Settings}
\label{app:settings}

\emph{GRPO.} TRL v1.17.1 (\texttt{GRPOTrainer}, \texttt{environment\_factory}), LoRA (rank 16,
$\alpha = 32$) on Qwen3 in bf16, groups of 8, temperature 0.7, top-$p$ 0.8, top-$k$
20, 512 tokens per turn, at most 2048 (E1) or 6144 (E2) tokens after the prompt, learning rate
$2 \cdot 10^{-5}$, no KL term, rollouts from vLLM 0.32.0 inside the training process. The evaluations
used Hugging Face Transformers on E1 and vLLM on E2. Thinking was off in all runs of this paper. A training run took
2.4--4.2 hours on one L4 on E1 (seeds~0--2) and 5--7 hours on one A100 80~GB on E2.

\emph{Methods without an RL reward.} One pass, 16 examples per step, peak learning rate $10^{-4}$ for
SFT, fixed before the first run. A method that clearly failed or fell behind on validation with
seed~0 could get one other setting, which DPO ($\beta = 0.5$) and \emph{SFT, blocks cut + rule loss}
(weight $\kappa = 0.1$) used.

\emph{E2 data.} The benchmark's gold solutions leave out lookups and checks that our rules require;
with these inserted, the gold solutions of all 114 base tasks (the official training and test tasks)
satisfy all rules and succeed. Of the 304 training tasks, 250 come from $\tau^2$-bench's full task
set, none with the same task family and set of sub-tasks as a validation or test task. The episodes
for the SFT start come from these tasks, from Qwen3-14B in 8-bit precision (FP8).

\section{Details of related work}
\label{app:related}

AgentLTL~\citep{elkoussy2026agentltl} trains Qwen3-4B with LoRA; its specification is layered and
first-order, and its reward adds answer correctness and the distance to a gold trace.
AgentSpec~\citep{wang2025agentspec} is a rule language with triggers and enforcement actions, Safety
Chip~\citep{yang2023safetychip} monitors a robot planner with LTL, and
LeanGuard~\citep{sankar2026leanguard} has past-time temporal rules in Lean with a proved decision
procedure, tested on $\tau^2$-bench. ProbGuard~\citep{wang2025probguard} predicts risk with a learned
Markov chain. ShieldAgent and GuardAgent~\citep{chen2025shieldagent,xiang2024guardagent} are LLM agents
that write code to check rules from policies or requests. The shield of MENTOR~\citep{anand2026mentor}, autoformalized
from a procedural manual, also guides the agent. On SOPBench,
ContrAgent~\citep{xiao2026contragent} reaches high safety at almost unchanged task success, and on
replayed AgentDojo~\citep{debenedetti2024agentdojo} runs of gpt-4o it lowers the attack success rate
from 47.7\% to 11.1\%. In VideoPkg's experiment~\citep{duan2026videopkg} on the same trajectories,
keeping the failed calls gave an accuracy of 45.3\%, deleting them 34.2\%.
Agent-Venus~\citep{venus2026agentvenus} also masks later steps that depend on a blocked call.

\end{document}